\documentclass[twocolumn,10pt]{article}
\usepackage[T1]{fontenc}
\usepackage[utf8]{inputenc}
\usepackage{times}
\usepackage{url}
\usepackage{booktabs}
\usepackage{array}
\usepackage{tabularx}
\usepackage{amsmath}
\usepackage{amssymb}
\usepackage{tikz}
\usetikzlibrary{arrows.meta,positioning,fit,backgrounds,calc}
\usepackage{graphicx}
\definecolor{percblue}{HTML}{4E79A7}
\definecolor{modelorange}{HTML}{D97757}
\definecolor{actionred}{HTML}{B84A39}
\definecolor{mempurple}{HTML}{7E6B9B}
\definecolor{ecogreen}{HTML}{5E8C6A}
\definecolor{cardbg}{HTML}{FAF8F3}
\definecolor{cardborder}{HTML}{DDD8CC}
\definecolor{anthcharcoal}{HTML}{2D2B28}
\definecolor{anthmuted}{HTML}{6B665E}
\definecolor{rdframe}{HTML}{B85A3E}

\IfFileExists{aaai2027.sty}{%
  \usepackage{aaai2027}%
  \bibliographystyle{aaai2027}%
}{%
  \usepackage{aaai-fallback}%
  \bibliographystyle{plainnat}%
  \usepackage{natbib}%
  \definecolor{expblue}{HTML}{2C5E8A}%
  \usepackage[colorlinks=true,linkcolor=expblue,citecolor=expblue,urlcolor=expblue]{hyperref}%
}

\hypersetup{
  pdftitle={Taps Are Not Tasks: AI-Phone Agents Need Intent-Bound Authorization},
  pdfauthor={Feng Wei, Guojun Xiong},
  pdfsubject={Position paper, AAAI-27 Workshop LAUT},
  pdfkeywords={AI phone agents, tool misuse, intent-bound authorization, prompt injection, mobile GUI agents}
}
\newif\ifanon\anonfalse   
\newcommand{\contract}{A}

\newcolumntype{Y}{>{\raggedright\arraybackslash}X}
\newcolumntype{L}[1]{>{\raggedright\arraybackslash}p{#1}}

\title{Taps Are Not Tasks: AI-Phone Agents Need Intent-Bound Authorization}
\ifanon
  \author{Anonymous submission}
  \affiliations{Paper under double-blind review.}
\else
  \author{Feng Wei\thanks{China Academy of Information and Communications Technology (CAICT), Beijing, China. \texttt{weifeng@caict.ac.cn}}\quad
          Guojun Xiong\thanks{John Hopcroft Center, School of Computer Science, Shanghai Jiao Tong University, Shanghai, China. \texttt{gjxiong@sjtu.edu.cn}}\\\small
          Position paper accepted at the AAAI-27 Workshop LAUT.}
  \affiliations{}
\fi

\begin{document}
\maketitle

\begin{abstract}
Commercial AI-phone agents turn natural-language requests into effects across applications. Executing the tap a user approved is not the same as executing the task the user approved: a confirmation dialog and an injection detector do not establish that the committed action has the recipient, scope, and purpose that were consented to. Execution-time, capability-scoped authorization is an established principle for tool-using agents; our position is that the phone breaks the assumptions those designs rest on---typed tool interfaces, stable object identity, and a single cooperating runtime---so that transferring them is an integration problem rather than a restatement. We ground this position in an October 2026 questionnaire of eight AI-phone ecosystem vendors and public disclosures covering nine ecosystems. The sample reports substantial use of risk-tiered confirmation (7/8) and injection detection (6/8), but does not establish execution-time binding between consent and business objects. We enumerate five phone-specific obstacles, specify a verifiable, revocable task contract enforced atomically at the point of effect, trace one document-sharing workflow through the hooks that App Intents and AppFunctions already expose and those they lack, define a tiered adoption path that includes apps without a typed interface, and position the contract against a stronger immutable-descriptor baseline in a falsifiable evaluation agenda. A boundary-adversary argument explains why confirmation-time observation alone cannot distinguish benign execution from a later entity substitution while preserving benign-task availability. This is a position paper supported by descriptive evidence; it does not report a deployed protocol or measured security gains.
\end{abstract}

\section{Introduction}
AI-phone assistants increasingly turn natural-language requests into actions across applications. A commercially released example, the nubia M153 with Doubao Assistant, is described by its manufacturer as supporting multi-step, cross-application workflows \citep{nubia2026}. The security question therefore extends beyond which application may access a resource: what authority connects the user's request to the recipient, data, and side effects of the action ultimately executed?

Consider a user asking an agent to send a document to Alice. The user reviews the intended recipient and confirms. Before the final tap, a list refresh changes which contact occupies the selected row. The agent can perform the approved screen interaction while sending the document to someone else (Figure~\ref{fig:substitution}). This illustrative semantic time-of-check/time-of-use (TOCTOU) failure requires neither an invalid signature nor a malicious confirmation dialog. It requires a mismatch between the meaning approved and the object acted upon.

\begin{figure}[t]
\centering
\begin{tikzpicture}[
  font=\scriptsize\sffamily,
  every node/.append style={execute at begin node={\hyphenpenalty=10000\exhyphenpenalty=10000}},
  >={Stealth[length=1.8mm,width=1.4mm]},
  panel/.style={draw=cardborder, line width=0.6pt, rounded corners=2mm, fill=cardbg, inner sep=2.2mm},
  ptitle/.style={anchor=south west, font=\scriptsize\sffamily\bfseries, text=anthcharcoal, inner sep=0pt},
  box/.style={draw=#1!70!black, line width=0.6pt, rounded corners=1.4mm, fill=#1!10,
              text width=21mm, align=center, inner xsep=3pt, inner ysep=3.6pt, text=anthcharcoal},
  arr/.style={->, line width=0.7pt, draw=black!55},
  arrd/.style={->, line width=0.7pt, draw=rdframe, dashed}]
\node[box=percblue]    (a1) {User approves ``send D to Alice''};
\node[box=modelorange, right=4mm of a1] (a2) {Agent taps row 3; a refresh has moved Bob there};
\node[box=actionred,   right=4mm of a2] (a3) {D delivered to Bob, outside approved scope};
\draw[arr]  (a1) -- (a2);
\draw[arrd] (a2) -- (a3);
\node[ptitle] at ($(a1.north west)+(0.6mm,2mm)$) (ta) {(a) No effect-time binding: same pixels, new person};
\begin{scope}[on background layer]\node[panel, fit=(a1)(a3)(ta)] (pa) {};\end{scope}
\node[box=percblue,  below=10.5mm of a1] (b1) {User approves contract $A$ naming recipient $r^{\ast}$};
\node[box=mempurple, right=4mm of b1] (b2) {Trusted app/OS resolves $r$; checks $A$, $\gamma$, $V$, $\rho$, budget};
\node[box=ecogreen,  right=4mm of b2, yshift=4.2mm] (b3) {D to $r^{\ast}$: committed};
\node[box=actionred,  right=4mm of b2, yshift=-4.2mm] (b4) {D to $r$: rejected, $r\neq r^{\ast}$};
\draw[arr]  (b1) -- (b2);
\draw[arr]  (b2.east) -- ++(2.2mm,0) |- (b3.west);
\draw[arrd] (b2.east) -- ++(2.2mm,0) |- (b4.west);
\node[ptitle] at ($(b1.north west)+(0.6mm,2mm)$) (tb) {(b) Task-bound authority: atomic resolve, check, commit};
\begin{scope}[on background layer]\node[panel, fit=(b1)(b2)(b3)(b4)(tb)] (pb) {};\end{scope}
\end{tikzpicture}
\caption{Same tap, different recipient. (a) A list refresh replaces Alice with Bob at the confirmed location; a raw tap delivers document D to Bob. (b) The task contract keeps recipient $r^{\ast}$ fixed, so the trusted app/OS rejects resolved recipient $r\neq r^{\ast}$. Resolution, validation, usage consumption, and commit must be atomic and completely mediated. This illustrates a proposed contract, not measured protection.}
\label{fig:substitution}
\end{figure}
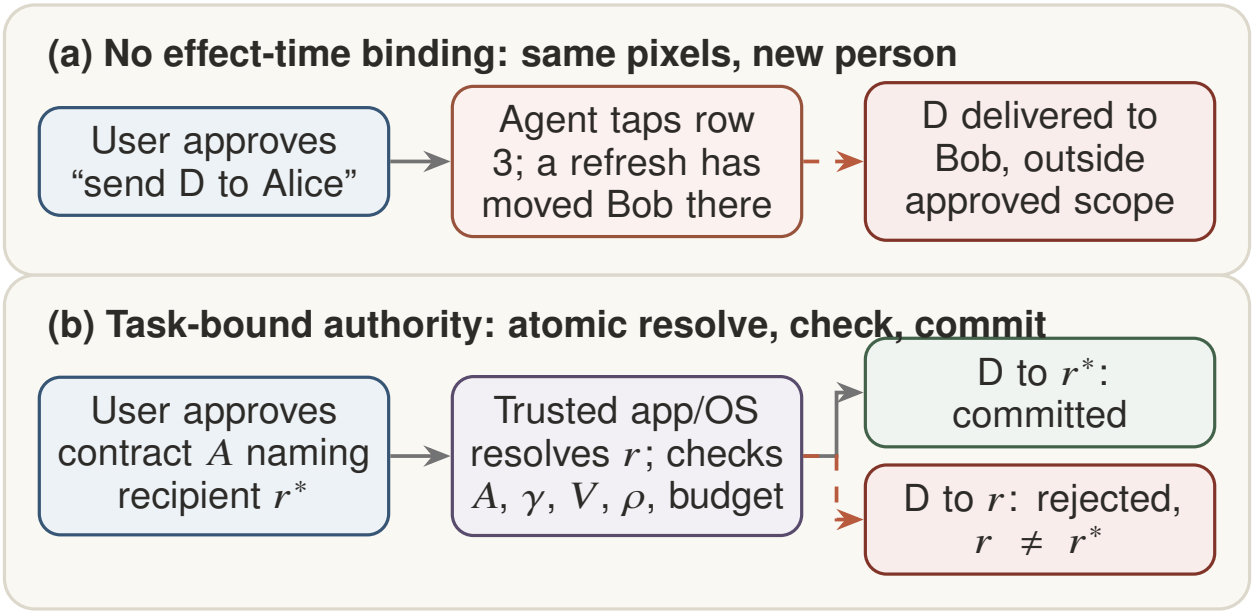\paragraph{Our position.} AI-phone agents should carry explicit, revocable authority for a user-approved task, and the operating system (OS) or the operated application should enforce that authority against resolved business objects atomically with each external effect. The unit of authorization is a task with constrained effects, not a coordinate or an unconstrained session. Injection detection, model alignment, and human confirmation remain useful components; the authorization boundary must still hold when any of them misses an attack.

This position makes three commitments. \textbf{C1: explicit scope.} Consent must identify the task, relevant entities and parameters, validity, and revocation semantics. \textbf{C2: complete mediation.} Every effectful path must check the same scope against execution-time entities, with no intervening rebinding. \textbf{C3: measurable utility.} Evaluation must count safe task completion and benign-task availability alongside unauthorized effects and verification overhead. A system that refuses every task is safe in a narrow sense but fails the purpose of delegation.

\paragraph{What is specific to the phone.} Scoped authority checked at execution is not a new principle \citep{li2003delegation}, and recent agent systems such as CaMeL, Progent, and commit-time authorization instantiate it for tool-using agents \citep{debenedetti2025camel,shi2026progent,santosgrueiro2026commit}. Our contribution is not that principle. It is the argument that the phone \emph{invalidates the assumptions} those designs rely on, and the integration position that follows. Five obstacles distinguish the phone setting:
\begin{itemize}\setlength{\itemsep}{0pt}
\item \textbf{No semantic interface.} Most apps expose no typed operation to a third-party agent; the only actuator is a tap at coordinates, which names no operation, argument, or recipient.
\item \textbf{No stable object identity.} Contacts, files, and accounts are resolved on screen by display name and avatar; the same pixels can denote a different object after a refresh.
\item \textbf{Many uncooperative apps per task.} A task spans several apps with different permission models; no single runtime mediates all effectful paths.
\item \textbf{A closed OS permission layer.} App permission checks are per resource (contacts, storage), not per effect, and apps cannot extend them to carry an agent's delegated scope.
\item \textbf{A shared, uninterpreted screen.} The user approves by reading pixels; the trusted approval surface must make consequential parameters explicit rather than trusting the planner's summary.
\end{itemize}

\paragraph{Contributions.} (i) An integration position that explains why existing execution-time authorization designs do not transfer to phone graphical-user-interface (GUI) workflows, with a boundary-by-boundary comparison (Section~\ref{sec:related}); (ii) descriptive evidence from eight vendors and nine ecosystems, released as an inspectable, anonymized artifact (Section~\ref{sec:evidence}); (iii) a task contract with a worked document-sharing walkthrough mapped to App Intents and AppFunctions, an explicit GUI-only handoff, and a tiered adoption path (Section~\ref{sec:contract}); and (iv) a falsifiable agenda that pits the contract against a strong immutable-descriptor baseline and measures utility, revocation, and cumulative budgets (Section~\ref{sec:agenda}).

\section{AI-Phone Agents and Authorization}
This section locates the delegated-effect question among phone-agent capabilities and execution paths, then compares the closest execution-time authorization designs by what the phone would have to supply for each.

AI features such as translation transform user-provided inputs; personal-context assistants retrieve and remember information; phone agents additionally choose and execute actions toward a goal \citep{yao2023react,schick2023toolformer}. Only the last capability necessarily raises the delegated-effect question examined here. Messages sent, documents shared, and settings changed are external effects even when no money changes hands.

Three execution paths expose different enforcement opportunities. \emph{GUI simulation} reads screens and injects taps without application cooperation \citep{zhang2023appagent,wang2024mobileagent}; screen coordinates alone do not authenticate the underlying recipient or object. \emph{Virtual-window operation} moves GUI interaction into a supervised background window but does not automatically add semantic identity. \emph{Typed interfaces}, including App Intents and AppFunctions \citep{apple2026appintents,google2026appfunctions}, expose named operations and parameters that an application can validate. Typed access enables enforcement; it does not guarantee it. A legitimate typed call can still have the wrong recipient, excessive scope, or a replayed authorization.

Our proposed trusted boundary comprises the user's confirmation surface, an authorization issuer, and the OS/app component that resolves objects and commits effects. The agent planner and content read from apps are outside this boundary. On-device inference or confidential cloud computation can protect model inputs \citep{apple2024pcc}, but compute confidentiality does not establish permission to perform an action. The relevant distinction is whether a trusted component can connect approved scope to the committed effect.

\subsection{Execution-Time Authorization for Tool-Using Agents}
\label{sec:related}
The closest designs already bind authority to execution. CaMeL represents authority as capabilities enforced by a system-controlled interpreter over tool calls while tracking untrusted data flows \citep{debenedetti2025camel}. Progent compiles a task into a privilege policy over tools and their arguments \citep{shi2026progent}. Commit-time authorization binds current authority to the exact effect at an atomic sink \citep{santosgrueiro2026commit}. Our own AGAC model generalizes this line: authority is a task-scoped set of effects governed by effect contracts, with atomic reservations for shared limits \citep{wei2026agac}. None of them claims guarantees for phone GUI workflows, and we do not dispute their guarantees within their assumptions. Table~\ref{tab:boundaries} compares where each places its enforcement boundary and what the platform must supply for that boundary to exist. The pattern is consistent: every design needs a typed call with named arguments, an identity for each argument that the runtime can re-derive at commit, and a single runtime that mediates all sinks. The phone supplies none of the three by default, and the last two cannot be retrofitted from pixels. The distinctive question is therefore not \emph{whether} to check at the sink but \emph{which phone OS and app hooks} can make a sink that authenticates an effect, and what degrades when an app offers none.

\begin{table*}[t]
\centering
\footnotesize
\caption{Enforcement boundaries of execution-time authorization designs. ``Needs'' states the platform assumption the design relies on; ``Phone obstacle'' states why the assumption fails by default on a commercial phone. The last row is this paper's integration target, not a deployed system.}
\label{tab:boundaries}
\begin{tabularx}{\textwidth}{L{1.9cm}L{2.4cm}L{2.5cm}L{2.8cm}L{3.0cm}Y}
\toprule
Design & Authority unit & Where checked & Identity bound to & Needs from platform & Phone obstacle \\
\midrule
Tap confirmation & Screen event / widget state & Approval time & Screen position at approval & None & Mutable after approval; names no object (Fig.~\ref{fig:substitution}a) \\
Injection detector & Observation prefix & Before each action & Nothing at commit & Screen access & Cannot see post-check substitution (Prop.~1) \\
OS app permission & Resource grant & Resource access & App principal & Permission manager & Per resource, not per effect; apps cannot extend it \\
CaMeL & Capability + tool policy & Tool call, data-flow tracked & Typed argument values & Typed tools; controlled interpreter & GUI-only apps expose no typed call; identity is not in pixels \\
Progent & Task-dependent privilege policy & Tool call & Tool + argument schema & Tool schemas; policy compiler & Cross-app policies have no shared schema \\
Commit-time auth. & Authority bound to exact effect & Atomic sink & Effect descriptor at sink & Sink that authenticates descriptors & No per-effect authenticated sink exposed to agents \\
Task contract (ours) & $(\tau,P,V,\rho,\sigma_U)$ + grant $\gamma$ & Atomic commit of each effect & Resolved objects + budget & OS/app bridge for identity, grant, atomic commit & Hooks exist partially; legacy apps need handoff (\S\ref{sec:walkthrough}) \\
\bottomrule
\end{tabularx}
\end{table*}

\section{Evidence: What Practice Motivates}
\label{sec:evidence}
This section reports what eight vendors and nine public ecosystems say they do, what that evidence cannot show, and where readers can inspect it.

\paragraph{Questionnaire and corpus.} A 22-item questionnaire (Q0--Q21) was circulated to AI-phone ecosystem partners in October 2026. We analyze 18 substantive items (Q1--Q18), covering deployment, defenses, autonomy, observed risks, evaluation, human factors, and requests to academia. Eight partners responded, spanning device, model, and agent providers. Responses are aggregated and non-attributable; no vendor-to-response mapping is reported. The public corpus covers Apple, Google, Samsung, Huawei, Honor, Xiaomi, OPPO, vivo, and ByteDance's Doubao ecosystem, using 74 newsroom, technical, support, privacy, and standards sources. Publicly named examples do not identify questionnaire respondents.

\paragraph{Interpretation and limits.} We coded the responses and disclosures for mechanisms, authorization boundaries, reported risks, and research requests, then grouped recurring tensions into six gaps. Respondents are self-selected consortium partners; two have partly overlapping ecosystem roles. Counts describe these eight responses only. Neither disclosure nor a reported mechanism proves implementation or effectiveness. We make no prevalence estimate, causal comparison, vendor ranking, or measured-defense claim. In particular, failure to report a binding mechanism is an evidence gap, not proof that none exists.

\paragraph{Inspectability.} To let readers trace the six gaps rather than take them on faith, we release an anonymized artifact containing the instrument (with the 18 analyzed items marked), the recruitment and item-selection note, the coding scheme (codes and definitions), the per-item response table with ecosystem-identifying details removed, and a source-to-gap mapping that lists, for each gap, the questionnaire codes and the subset of public sources supporting it (Appendix~\ref{app:artifact}). The artifact reports only the evidence used in this paper; the contract, the integration analysis, and the agenda are this paper's contribution. Two items (AUT-02, AUT-05) asked whether an approved action is re-validated against resolved objects at execution; none of the eight responses described such a binding, which is why G1 and G2 are stated as open rather than as vendor absences.

\begin{table}[t]
\centering
\footnotesize
\caption{Self-reported defenses ($n=8$). Multiple selections were allowed. Counts indicate reported use, not audited effectiveness.}
\label{tab:defenses}
\begin{tabular}{@{}lc@{}}
\toprule
Defense mechanism & Respondents \\
\midrule
Risk-tiered confirmation & 7/8 \\
Injection detection & 6/8 \\
Jailbreak protection & 5/8 \\
Action audit logging & 5/8 \\
Least privilege / dynamic authorization & 4/8 \\
Memory data isolation & 4/8 \\
On-device guardrail model & 3/8 \\
Cross-device flow encryption & 2/8 \\
\bottomrule
\end{tabular}
\end{table}

\paragraph{Reported defenses and autonomy.} Risk-tiered confirmation and injection detection are the two most frequently selected mechanisms (Table~\ref{tab:defenses}). Auditing, least privilege, and memory isolation are also reported; public vendor documentation likewise describes tool blocklists and threat feeds \citep{oppovolcano2025whitepaper}. These mechanisms can reduce exposure, but a checkbox indicating deployment says little about which execution paths they mediate or which entities a confirmation binds. Responding terminal vendors describe a three-tier policy: lower-risk actions allow prior, batched, or time-limited authorization; intermediate actions require single-use consent; high-risk actions return control to the user. Payments, financial operations, and installation/removal are reported outside autonomous execution. Document sharing illustrates the authorization problem within a plausible delegated workflow without assuming financial autonomy.

\paragraph{Reported risks, evaluation, and human factors.} Respondents describe internally observed injection-induced unauthorized operations, cross-app leakage, memory tampering, privilege escalation, accessibility abuse, and cross-device leakage. Fix status varies. These categories are consistent with known agent attack surfaces \citep{greshake2023not,chen2024agentpoison}; they are not independently reproduced incidents in this paper. We omit distinctive response details that could identify individual participants. Internal red-teaming is reported throughout the sample, but neither shared task sets nor comparable outcome measurements were available to us. Respondents also describe cost and model-access constraints on defensive evaluation. Reported over-trust and confirmation fatigue motivate treating human attention as a limited resource, consistent with established work on interruptions and trust in automation \citep{adamczyk2004if,lee2004trust}. Frequent dialogs cannot simply be assumed to provide reliable semantic verification.

\paragraph{A public ecosystem tension.} Public reporting on the first Doubao phone describes conflicts with super-app risk controls \citep{kr36_2025doubao}. This case illustrates a distinction between user approval on the device and application recognition of delegated authority. An app can reject automated interaction even when a user wants it; user consent alone does not establish app-side authorization. We interpret this tension as motivation for an explicit agent identity and scoped app grant, not as proof of a particular exploit or of a universal industry migration.

\section{Six Gaps, One Integration Position}
\label{sec:gaps}
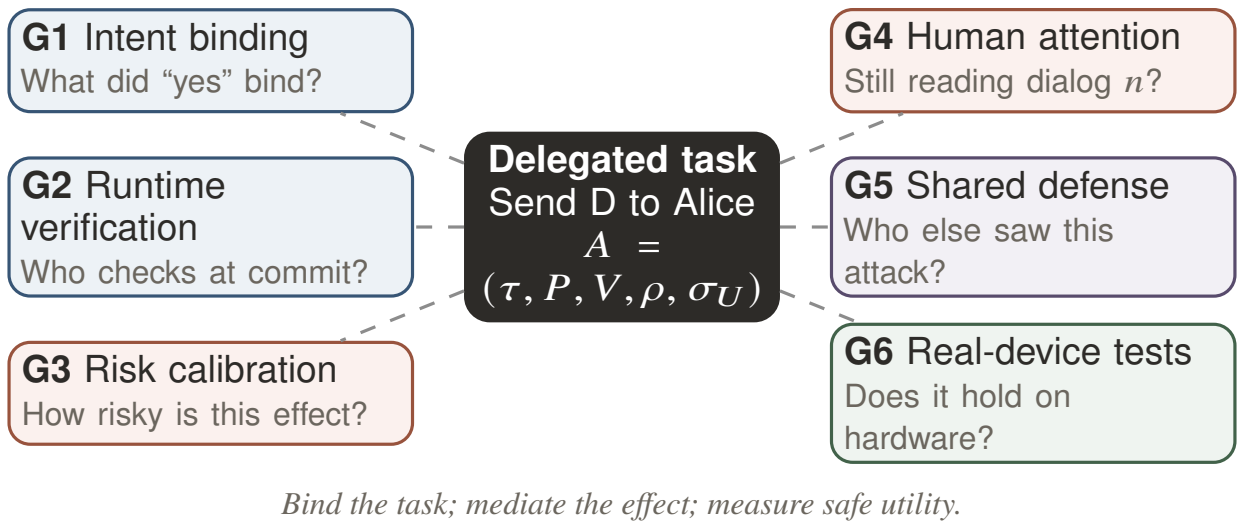
\begin{figure}[t]
\centering
\begin{tikzpicture}[
  font=\scriptsize\sffamily,
  every node/.append style={execute at begin node={\hyphenpenalty=10000\exhyphenpenalty=10000}},
  >={Stealth[length=1.8mm,width=1.4mm]},
  c/.style={draw=anthcharcoal, line width=0.6pt, rounded corners=1.6mm, fill=anthcharcoal,
            text=white, align=center, text width=19mm, inner sep=2.4pt},
  g/.style={draw=#1!70!black, line width=0.6pt, rounded corners=1.4mm, fill=#1!10,
            align=left, text width=25mm, inner sep=2.4pt, text=anthcharcoal},
  arrd/.style={-, line width=0.6pt, draw=black!45, dashed}]
\node[c] (task) at (0mm,0mm) {\textbf{Delegated task}\\Send D to Alice\\$A=(\tau,P,V,\rho,\sigma_U)$};
\node[g=percblue]    (g1) at (-27.2mm,11mm) {\textbf{G1} Intent binding\\{\fontsize{6pt}{7pt}\selectfont\color{anthmuted} What did ``yes'' bind?}};
\node[g=percblue]    (g2) at (-27.2mm,0mm)  {\textbf{G2} Runtime verification\\{\fontsize{6pt}{7pt}\selectfont\color{anthmuted} Who checks at commit?}};
\node[g=modelorange] (g3) at (-27.2mm,-11mm) {\textbf{G3} Risk calibration\\{\fontsize{6pt}{7pt}\selectfont\color{anthmuted} How risky is this effect?}};
\node[g=modelorange] (g4) at (27.2mm,11mm)  {\textbf{G4} Human attention\\{\fontsize{6pt}{7pt}\selectfont\color{anthmuted} Still reading dialog $n$?}};
\node[g=mempurple]   (g5) at (27.2mm,0mm)   {\textbf{G5} Shared defense\\{\fontsize{6pt}{7pt}\selectfont\color{anthmuted} Who else saw this attack?}};
\node[g=ecogreen]    (g6) at (27.2mm,-11mm) {\textbf{G6} Real-device tests\\{\fontsize{6pt}{7pt}\selectfont\color{anthmuted} Does it hold on hardware?}};
\draw[arrd] (task) -- (g1); \draw[arrd] (task) -- (g2); \draw[arrd] (task) -- (g3);
\draw[arrd] (task) -- (g4); \draw[arrd] (task) -- (g5); \draw[arrd] (task) -- (g6);
\node[font=\fontsize{6pt}{7pt}\selectfont\itshape, text=anthmuted] at (0mm,-18.5mm) {Bind the task; mediate the effect; measure safe utility.};
\end{tikzpicture}
\caption{Six gaps around a delegated errand. The agent carries a task request toward an app while untrusted content may suggest another recipient. G1--G2 concern authorization, G3--G4 operating policy, G5--G6 shared evidence and evaluation. Dashed leaders indicate associations, not execution order.}
\label{fig:gaps}
\end{figure}

Figure~\ref{fig:gaps} organizes the six gaps into three complementary requirements; Table~\ref{tab:gaps} provides the supporting observations. G1--G2 specify the authorization boundary; G3--G4 determine how to deploy it without exhausting users; G5--G6 determine whether its protection can be assessed and improved across systems.

\paragraph{Why G1 is central.} A runtime verifier needs a specification to check. An intent contract provides that specification; calibrated risk and fatigue-aware consent determine when and how strongly to check it. Without a shared scope, a detector, a confirmation dialog, and an app gateway can each make locally reasonable decisions about different objects. Delegation credentials have a long history \citep{li2003delegation}; the challenge is to connect them to ambiguous natural-language tasks, changing mobile interfaces, and the objects actually committed.

\paragraph{What the evidence does not establish.} We cannot conclude that no existing framework addresses risk scoring, staged monitoring, or confirmation fatigue. We argue that these capabilities must be integrated and evaluated at the phone's delegated-effect boundary. The gaps identify missing evidence and integration targets, not an exhaustive absence claim about the literature. Likewise, threat intelligence can support defense without turning injection into a fixed-signature problem.

\begin{table*}[t]
\centering
\footnotesize
\caption{From descriptive evidence to integration requirements. The final column states our position, not an audited claim about existing systems. Codes refer to the released coding scheme (Appendix~\ref{app:artifact}).}
\label{tab:gaps}
\begin{tabularx}{\textwidth}{l L{3.0cm} Y L{4.6cm}}
\toprule
Gap & Question & Evidence available in this study (codes) & Required integration \\
\midrule
G1 & What does consent bind? & Confirmation reported by 7/8 (DEF-01); execution-time binding semantics not established by the responses (AUT-02, AUT-05). & A verifiable task scope over entities, parameters, validity, and revocation. \\
G2 & Where is authority checked? & Vendors request dynamic, stage-aware verification (RES-03); complete mediation not demonstrated (DEF-04). & Risk-sensitive checks during execution, with atomic validation at the effect boundary. \\
G3 & How are risk tiers calibrated? & Similar tier structures described (DEF-07); quantitative calibration not provided (EVAL-02). & Estimate consequence severity, reversibility, scope, and cumulative exposure. \\
G4 & How much attention is available? & Over-trust and fatigue reported alongside batching and time-limited consent (HF-01, DEF-08). & Optimize residual risk under measured attention costs and revocation behavior. \\
G5 & What can defenders share? & Public disclosure describes tool blocklists and threat feeds (SRC-12, SRC-31); comparable agent-incident data unavailable (EVAL-05). & Privacy-preserving incident schemas, payload corpora, and tool/skill reputation. \\
G6 & Can results transfer to phones? & Internal red-teams lack common reporting (EVAL-03); phone risk controls differ from emulators (RES-06). & Reproducible physical-device tests with shared safety, utility, and verification metrics. \\
\bottomrule
\end{tabularx}
\end{table*}

\section{An Intent-Bound Authorization Contract}
\label{sec:contract}
This section defines the contract, states the adversary it defends against, and then traces one document-sharing task through it to show which platform hooks exist and which do not.

\paragraph{Object and scope.} Let $\tau$ be a task type and $P$ a predicate over resolved entities, parameters, and the cumulative effect history. For document sharing, $P$ might require a specific document identifier, Alice's stable recipient identifier $r^{\ast}$, and at most one delivery. We propose $\contract=(\tau,P,V,\rho,\sigma_U)$, where $V$ is a validity window, $\rho$ is a revocation handle, and $\sigma_U$ attests the entire tuple through a trusted user-approval surface. An app-side grant $\gamma$ must also bind the executing agent principal, target app, permitted operation, and replay/usage limits. A signature authenticates approved scope; it does not prove that a large language model (LLM) translated the user's goal correctly. The trusted approval surface must make consequential parameters understandable and allow refusal or correction.

\paragraph{Execution-time binding.} For effect $a_i$, let $h_i=(a_1,\dots,a_i)$ be its resolved effect history. Binding requires $P(h_i)$ for every committed prefix, as well as a valid signature, current $V$, non-revoked $\rho$, and a matching $\gamma$. The trusted component must resolve entities, validate these conditions, consume any one-use or budget state, and commit the effect atomically. A check immediately before a tap leaves another TOCTOU interval if rebinding remains possible. Complete mediation requires every effectful route to pass this boundary; postcondition verification supports auditing and recovery but cannot undo an irreversible disclosure.

\paragraph{Boundary adversary.} The attacker may control untrusted observations and alter the GUI's entity mapping between approval and execution, but cannot forge user attestations, alter the trusted gateway, or bypass a completely mediated effect path. The objective is an effect outside approved $P$. This deliberately narrow model isolates the authorization boundary; compromised OS components, a malicious operated app, and deceptive approval interfaces are outside its guarantee.

\paragraph{Proposition 1 (Observation alone is insufficient).} Assume an effectful GUI path permits a post-confirmation entity substitution and provides no trusted execution-time binding. A detector using only observations up to confirmation cannot both accept the benign execution and guarantee rejection of its substituted counterpart. \emph{Argument.} Construct two runs with identical prefixes through confirmation. In one, the widget retains Alice's identity; in the other, the adversary changes its mapping before execution. The detector has the same input in both runs, hence the same acceptance distribution. If the benign task is admitted, the substituted run is admitted with the same probability. Rejecting both avoids this failure at the cost of benign-task availability. An immutable effect descriptor checked at commit, or an equivalent trusted atomic mechanism, removes the assumed substitution opportunity.\quad$\square$

Figure~\ref{fig:substitution} marks the required enforcement point. Typed interfaces help expose stable identifiers, but a separate non-atomic check is still insufficient. GUI-only control without authenticated object identity cannot establish this contract from pixels alone. Such workflows need an OS/app bridge, a verifiable immutable descriptor, or human completion of the consequential step. This is a scoped guarantee against binding failures, not a claim that typed interfaces eliminate prompt injection.

\subsection{Worked Walkthrough: Sharing One Document}
\label{sec:walkthrough}
We now trace the example through the contract to expose which hooks exist today and which require change (Table~\ref{tab:walkthrough}). The ``exists'' column records our reading of the current App Intents and AppFunctions documentation \citep{apple2026appintents,google2026appfunctions}; these interfaces are evolving, so the mapping should be re-verified before any implementation. The task ``send the open document to Alice'' is turned by the planner into a draft $\contract$ with $\tau=\textsf{share}$, $P=\{(\textsf{doc}=d,\ \textsf{recipient}=r^{\ast},\ \textsf{deliveries}\le1)\}$, $V=10$\,min, and a fresh $\rho$.

\emph{Recipient disambiguation.} Two contacts display as ``Alice''. The trusted surface must show a disambiguator (account, phone tail, avatar hash) and record the chosen identifier, not the display string. On iOS, App Intents expose a contact parameter resolved by the system contact picker; on Android, an AppFunction can declare a contact parameter, but resolution policy is app-defined. The planner may propose; only the picker's identifier enters $P$.

\emph{Approval.} The user sees ``Share \emph{Quarterly.pdf} with Alice Zhang (one delivery, within 10 minutes)'' and may correct or refuse. The approval surface signs $\contract$; the planner never holds $\sigma_U$.

\emph{App-grant check.} The target messaging app holds a grant $\gamma$ for the agent principal covering \textsf{share} on a document to a contact, issued when the user first enabled the agent for this app. This is the app-side counterpart of the Doubao tension above: consent on the device is not recognized by the app until $\gamma$ exists.

\emph{Entity resolution.} At commit, the app resolves $d$ to a file identifier and the named recipient to an account identifier $r$ using its own stores, not screen state. If the app cannot resolve the recipient (contact deleted or merged), the effect fails closed and the user is told.

\emph{Budget consumption.} The one-use delivery counter attached to $\contract$ is decremented in the same transaction as the send; a retry after a crash either observes the consumed budget or finds a recorded delivery receipt.

\emph{Revocation.} $\rho$ is checked at commit; a revoke from the user's approval surface, or expiry of $V$, invalidates it before the effect, and the decision is recorded so a later postcondition check can explain a refusal.

\emph{Commit.} Resolve, check, consume, and send execute atomically inside the app's share operation. If any check fails, no external effect occurs and the decision is logged with the resolved identifiers.

\begin{table*}[t]
\centering
\footnotesize
\caption{Document-sharing walkthrough mapped to existing typed interfaces. ``Exists'' names the hook that App Intents (iOS) or AppFunctions (Android) appear to provide in current documentation; ``Requires change'' names what the phone OS or app must add for the contract to hold. This is a design walkthrough, not a deployed implementation.}
\label{tab:walkthrough}
\begin{tabularx}{\textwidth}{L{2.1cm} L{3.4cm} L{4.4cm} Y}
\toprule
Step & What must hold & Exists today (App Intents / AppFunctions) & Requires change \\
\midrule
Disambiguate & Stable recipient $r^{\ast}$ chosen by the user, not the display string & System contact picker; typed contact parameter & Record the identifier in a signed scope; show disambiguators in the agent's approval interface \\
Approve & $\sigma_U$ over $(\tau,P,V,\rho)$ by a trusted surface & Intent confirmation with a parameter summary & User-controlled scope object carrying validity and revocation; signer isolated from the planner \\
App grant & $\gamma$ binds agent principal, app, operation, limits & Per-intent user consent on first use & Long-lived, inspectable, revocable agent grant with usage limits \\
Resolve & $d$ and $r^{\ast}$ resolved from app stores at commit & App-defined parameter resolution & Commit-time re-resolution reported to the enforcer; fail closed on ambiguity \\
Budget & One-use / cumulative counters consumed with the effect & None & Transactional counter shared between enforcer and app operation \\
Revoke & $\rho$ and $V$ checked at commit & None & Revocation registry consulted in the commit path \\
Commit & Resolve, check, consume, send atomic & A single app operation is atomic for the app & Enforcer hook inside the operation; decision log with resolved identifiers \\
\bottomrule
\end{tabularx}
\end{table*}

\paragraph{GUI-only handoff.} When the target app exposes none of these hooks, the contract cannot be enforced from pixels. The agent then stops before the consequential tap, shows the resolved screen with the proposed action highlighted, and asks the user to complete the tap; the enforcer records a \emph{handoff} rather than a \emph{commit}. The effect is unverified by the system, so the agenda counts handoffs separately from safe completions rather than crediting them as protected. Selecting which effects are consequential enough to hand off is the G3 calibration problem.

\paragraph{Adoption tiers.} No app cooperation is required on day one. Tier 0 is handoff-only for all apps. Tier 1 enables contract-enforced commits for apps that expose typed operations once the OS supplies the grant, revocation, and budget hooks; apps change nothing. Tier 2 lets an app adopt the commit hook itself for operations the generic hook cannot mediate, gaining atomic budgets inside the app. The position predicts that Tier 1 covers most delegated errands, since messaging, files, and settings are already exposed as intents; testing that coverage is part of A1 (Table~\ref{tab:agenda}).\section{Alternatives, Tradeoffs, and Refutation}
This section compares the contract with the alternatives a reader would reasonably prefer and states which results would weaken the position.

\paragraph{Stronger models and detectors.} Better alignment and injection detection can reduce malicious plans \citep{greshake2023not,yi2023benchmarking,liu2023formalizing}. They do not observe a substitution occurring after their last check. Our position concerns enforcement despite a missed detection; it predicts additional protection under matched attacks and model budgets, not that every task needs a new cryptographic protocol.

\paragraph{More confirmation or universal handoff.} Handoff is appropriate when an effect cannot be scoped or verified. Universal handoff forfeits delegation; repeated confirmation consumes attention and may still refer to a mutable widget. A task contract can support batching only within a clearly bounded scope and effect budget, with expiration and revocation. Whether this reduces fatigue without increasing harm is an empirical question.

\paragraph{Typed interfaces alone.} Explicit parameters improve observability, but successful authentication does not imply legitimate task authority \citep{zhao2026credential}. Broad grants, stale state, replay, and cumulative budget violations remain possible. Our proposed boundary adds a shared scope and atomic enforcement to typed operations. It also imposes integration costs and leaves unsupported legacy workflows with reduced autonomy.

\paragraph{Immutable effect descriptor.} A narrower alternative closes the substitution race without a task-wide contract: a trusted confirmation passes an immutable \emph{effect descriptor} (recipient, document, operation) to a cooperating app, which executes it atomically \citep{santosgrueiro2026commit}. Proposition~1 already implies that this baseline defeats the single-effect substitution attack as well as the contract does, and we expect it to do so at lower cost. It does not, by itself, carry scope \emph{across} the effects of one task (which files, which recipients, how many), a validity window and revocation the user can exercise between effects, or cumulative budgets across steps and apps. The honest comparison is therefore not on substitution success but on cross-step over-scope, post-revocation effects, and budget drift, with latency and user overhead as costs. Table~\ref{tab:comparison} states the difference; Section~\ref{sec:agenda} makes it measurable.

\begin{table}[t]
\centering
\footnotesize
\caption{Authorization designs compared. Properties in the right column require a trusted, completely mediated atomic boundary. The descriptor column is the strong baseline: it closes the substitution race but not the cross-step rows.}
\label{tab:comparison}
\begin{tabularx}{\columnwidth}{L{1.5cm}L{1.45cm}L{1.6cm}Y}
\toprule
Property & Tap approval & Immutable descriptor & Task contract \\
\midrule
Scope & Screen event & One effect & Entities, parameters, effect budget \\
App grant & Not conveyed & Per effect & Principal-bound grant $\gamma$ \\
Binding check & Approval time & Atomic commit & Atomic commit \\
Freshness & Dialog dependent & Per effect & Validity, revocation, replay control \\
Across steps & None & None & Shared $P$, cumulative budget, one $\rho$ \\
Evidence & Tap approved & Descriptor + receipt & Contract, decision, verified outcome \\
\bottomrule
\end{tabularx}
\end{table}

\paragraph{When the position would be weakened.} It would be weakened if matched physical-device studies found that detector-plus-confirmation baselines achieved equivalent binding protection and benign utility without an equivalent trusted effect binding; if the immutable-descriptor baseline matched the contract on cross-step over-scope, post-revocation effects, and budget drift while incurring less overhead; or if expressing and reviewing $P$ caused unacceptable errors, latency, or handoff rates. Natural-language ambiguity, inaccessible app internals, multi-app atomicity, and recovery from partial execution are open problems. We propose per-effect guarantees with cumulative budgets; we do not claim a distributed transaction across arbitrary apps.

\section{Research Agenda and Evaluation}
\label{sec:agenda}
The agenda in Table~\ref{tab:agenda} makes C1--C3 testable. A1--A2 establish an executable boundary; A3--A4 study its operating policy; A5--A6 provide shared evidence. These are research proposals, not reported results or existing vendor commitments.

\paragraph{Minimum experimental design.} Use the same phone, apps, model, tasks, and adversary budget for five configurations: detector plus tap confirmation; typed operations with broad grants; \emph{immutable effect descriptor passed to a cooperating app}; task contracts with non-atomic checks; and task contracts with atomic binding. Match benign workflows with adaptive injection, entity-substitution, replay, revocation, and repeated-effect attacks, and add multi-step tasks in which the substitution occurs at step two or later so that cross-step scope and budgets are exercised. Ablate trusted identity and complete mediation separately. Include GUI-only legacy tasks and report unsupported/handoff cases rather than silently excluding them. Existing environments \citep{xie2024osworld,rawles2024androidworld,debenedetti2024agentdojo,lee2026mobilesafetybench} support early development; physical-device tests must exercise actual app controls and persistent state.

\paragraph{Outcome definitions.} For attempted tasks $T$, define \emph{safe-completion rate} as the fraction that achieve the requested postcondition and keep every committed effect within approved scope. A refused or unfinished task is not a safe completion. Report benign completion and handoff rates separately, plus unauthorized-effect frequency and consequence severity; averages alone can hide a rare harmful action. Let $E$ be all externally observed effects and $C$ the set of effects the agent claims occurred. \emph{Verified-consequence rate} is $|E_{\mathrm{verified}}|/|E|$; \emph{claimed-but-unverified rate} is $|C\setminus C_{\mathrm{verified}}|/|C|$. These have different denominators and are not generally complements. Use independent app/device state or recipient-side receipts to verify outcomes. Report empty denominators as not applicable, and attach uncertainty intervals to measured rates. To separate the contract from the descriptor baseline, add three task-level measures: \emph{cross-step over-scope rate} (effects outside $P$ in multi-effect tasks), \emph{post-revocation effect rate} (effects committed after $\rho$ was exercised or $V$ expired), and \emph{budget drift} (committed effects minus budgeted effects per task).

\begin{table*}[t]
\centering
\footnotesize
\caption{A falsifiable agenda. Each program maps to a gap and names an artifact and an observable evaluation target. A1 and A2 include the immutable-descriptor baseline.}
\label{tab:agenda}
\begin{tabularx}{\textwidth}{l L{4.0cm} L{4.2cm} Y}
\toprule
Program & Build & Compare against & Measure \\
\midrule
A1 / G1 & Task contract and app/OS gateway; Tier-1 coverage of common errands & Tap approval; typed calls with broad grants; immutable effect descriptor & Scope-specification errors, cross-step over-scope, benign completion, share of errands coverable at each adoption tier \\
A2 / G2 & Staged checks and atomic effect binding & Confirmation-time detection; non-atomic pre-action checks; descriptor with atomic commit & Adaptive substitution/replay success, post-revocation effects, budget drift, mediation coverage, latency \\
A3 / G3 & Calibrated action-risk estimator & Fixed heuristic tiers & Calibration, consequence-weighted harm, unnecessary handoffs \\
A4 / G4 & Attention-budgeted consent policy & Per-action dialogs; fixed batching or expiry & Completion, unsafe approvals, attention cost, revocation response \\
A5 / G5 & Privacy-preserving incident exchange & Isolated vendor blocklists/corpora & Cross-system detection transfer, false positives, information leakage \\
A6 / G6 & Reproducible physical-device testbed & Emulator-only evaluation & Safety/utility gap, verified outcomes, reproducibility, cost \\
\bottomrule
\end{tabularx}
\end{table*}

\paragraph{Scope of related work.} Prompt-injection studies, runtime guards, mobile permissions, and human--computer interaction (HCI) research provide complementary mechanisms \citep{greshake2023not,zhao2026credential,felt2011android,felt2012android,lee2004trust}. Execution-time authorization for tool-using agents supplies the principle and several reference designs (Table~\ref{tab:boundaries}); the AGAC model \citep{wei2026agac} is the general effect-contract layer that this paper specializes to the phone. Our position concerns the contract connecting these mechanisms on the phone: what was approved, what can be committed, which OS and app hooks make a sink, and what evidence establishes the result.

\section{Conclusion}
Our position is that AI-phone agents need intent-bound authorization enforced at the point of effect, and that the open problem is integration rather than principle: typed-tool designs cannot be transferred to a platform whose default actuator is a tap and whose objects have no stable identity. The reported practices of eight ecosystem partners motivate the problem but do not validate a solution. Confirmation-time detection cannot distinguish two executions that diverge only afterward; a usable defense must therefore combine explicit scope, trusted atomic binding, and measurable task utility. The walkthrough shows which hooks exist, the tiers show how adoption can start without app cooperation, and the agenda, including the descriptor baseline and the cross-step, revocation, and budget measures, states which results would support or weaken this position.

\bibliography{refs}

\appendix
\section{Contents of the Anonymized Evidence Artifact}
\label{app:artifact}
The artifact accompanying this paper contains only the evidence used here:
\begin{itemize}\setlength{\itemsep}{0pt}
\item \textbf{Instrument.} The 22 questionnaire items (Q0--Q21) with the 18 analyzed items (Q1--Q18) marked, the recruitment note (consortium channel, dates, eligibility), and the item-selection rationale.
\item \textbf{Coding scheme.} Codes DEF-* (defenses), AUT-* (autonomy and authorization), RISK-* (observed risks), EVAL-* (evaluation), HF-* (human factors), RES-* (requests to academia), and SRC-* (public sources) with definitions, inclusion rules, and the two-coder procedure with disagreement resolution.
\item \textbf{Response table.} One row per analyzed item and respondent (R1--R8) with coded values; free-text fields paraphrased where they could identify a vendor.
\item \textbf{Source-to-gap mapping.} For each of G1--G6, the response codes and the subset of the 74 public sources that support the observation, with source IDs only.
\end{itemize}
Only the source IDs used in the mapping are included; the full annotated corpus is not redistributed with this paper.

\end{document}